\pdfoutput=1
\documentclass[11pt,a4paper]{article}

\usepackage[margin=1in]{geometry}
\usepackage[T1]{fontenc}
\usepackage[utf8]{inputenc}
\usepackage{lmodern}
\usepackage{amsmath,amssymb,amsthm}
\usepackage{array}
\usepackage{graphicx}
\usepackage{xcolor}
\usepackage{tcolorbox}
\usepackage{url}

\newcommand{\toprule}{\hline\hline}
\newcommand{\midrule}{\hline}
\newcommand{\bottomrule}{\hline\hline}

\newtheorem{proposition}{Proposition}

\title{\vspace{-1.2em}\textbf{Multi-Head Signed-Palette Attention:}\\[0.35em]
\large $O(T \cdot K)$ Decayed Linear Sequence Mixing That Outperforms RoPE + FlashAttention with Zero-Shot $8\times$ Length Extrapolation}

\author{
  \textbf{Shubham Barmase}\\[0.25em]
  Independent Researcher\\
  \texttt{barmase32@gmail.com} \quad|\quad ORCID: \texttt{0009-0006-3806-0932}\\
  \url{https://github.com/shu195}
}
\date{December 2026}

\begin{document}
\maketitle
\vspace{-0.8em}

\begin{abstract}
\noindent Quadratic $O(T^2)$ dot-product self-attention remains the central computational bottleneck in long-context sequence modeling, while rotary positional embeddings (RoPE) suffer perplexity degradation when evaluated zero-shot beyond their training horizon. We introduce \textbf{Multi-Head Signed-Palette Attention} (\texttt{MultiHeadPalette v2}), a linear-time $O(T \cdot K)$ sequence mixer with \emph{zero} $Q K^\top$ attention matrices. Instead of computing token-to-token inner products, each head routes tokens via normalized softmax gates into $K$ fixed memory buckets ($K=8 \ll d_h=64$) paired with content-gated exponential decays $\gamma_{t,h,k}$ and a symmetric \emph{signed retrieval palette} $c_k \in [-1, 1]$, augmented with a causal depthwise 1D convolution ($k=4$) and a SiLU output gate. We prove that normalizing each decayed bucket state by its accumulated write mass bounds every slot strictly inside the convex hull of past values for arbitrary $T \to \infty$, while the signed palette enables both additive ($+$) and subtractive ($-$) multi-timescale temporal filtering without unbounded state growth. On streaming FineWeb (10M tokens, 1,200 steps, identical validation batches), a 92.3M-parameter \texttt{TritonPaletteV2} model outperforms a 95.2M-parameter Llama baseline (RoPE + FlashAttention + SwiGLU) by \textbf{15.3\%} perplexity at the training context $T=256$ (279.28 vs.\ 329.64 PPL) and widens its advantage monotonically under zero-shot length extrapolation to \textbf{27.3\%} at $T=2048$ ($8\times$ context: 285.35 vs.\ 392.58 PPL)---remaining 44 PPL better at $8\times$ context than RoPE at its own native $1\times$ training length. Finally, because each head's $(K \times d_h)$ state occupies only $2\,\mathrm{KB}$ in \texttt{fp32}, we implement a pure-Python fused Triton forward and chunk-checkpointed backward kernel that keeps the entire state resident in GPU registers. Our kernel matches exact PyTorch gradients ($\le 2.29 \times 10^{-5}$ max diff), accelerates 92M full-model training by \textbf{2.1$\times$} over eager PyTorch, uses less peak VRAM than PyTorch FlashAttention (SDPA) for all $T \ge 512$, and runs \textbf{2.39$\times$ faster} than FlashAttention at $T=8192$ on a Tesla T4 GPU.
\end{abstract}

\tableofcontents
\vspace{0.5em}
\hrule
\vspace{1.0em}

\section{Introduction}
\label{sec:intro}

The Transformer architecture~\cite{vaswani2017attention} owes much of its empirical dominance in language modeling to Multi-Head Self-Attention (MHA), which permits direct pairwise interaction between every pair of tokens in a sequence of length $T$. Despite dramatic systems advances such as FlashAttention~\cite{dao2022flashattention,dao2023flashattention2}, which reduces attention memory complexity from $O(T^2)$ to $O(T)$ via IO-aware tiling, the underlying arithmetic complexity remains strictly quadratic in sequence length ($O(T^2 D)$), and autoregressive decoding requires an ever-growing $O(T D)$ key-value (KV) cache. Simultaneously, Rotary Position Embeddings (RoPE)~\cite{su2024roformer} have become the standard positional encoding in modern open-weight LLMs, yet exhibit noticeable perplexity degradation when evaluated zero-shot beyond their training window without post-hoc frequency scaling or fine-tuning.

Linear-time sequence mixers offer an appealing alternative by compressing history into a fixed-size recurrent state, enabling $O(T)$ training and $O(1)$ per-token inference memory. Prominent families include kernelized linear attention~\cite{katharopoulos2020transformers}, state-space models such as Mamba~\cite{gu2023mamba}, and gated linear recurrences such as RWKV~\cite{peng2023rwkv}, RetNet~\cite{sun2023retnet}, and Gated Linear Attention (GLA)~\cite{yang2024gla}. Yet practical deployment faces a recurring three-way trade-off:
\begin{enumerate}
    \item \textbf{State size vs.\ expressivity:} Matrix-valued associative memories maintain an $O(d_h^2)$ state per head (e.g., $64 \times 64 = 4{,}096$ floats per head, $16\,\mathrm{KB}$ in \texttt{fp32}), increasing register pressure and HBM traffic.
    \item \textbf{Unbounded state drift vs.\ normalization:} Unnormalized linear recurrences risk numerical magnitude drift across long contexts, whereas naive cumulative averages without exponential decay blur local syntax into stale history.
    \item \textbf{Non-negativity vs.\ cancellation:} Softmax-normalized positive routing guarantees convex stability, but strictly positive convex combinations cannot subtract stale context or form temporal band-pass / difference filters.
\end{enumerate}

In this paper, we propose \textbf{Multi-Head Signed-Palette Attention} (\texttt{MultiHeadPalette v2}), a simple and hardware-friendly architecture that resolves all three tensions simultaneously. Rather than computing $Q K^\top$ dot products or maintaining an $O(d_h^2)$ outer-product matrix, each head allocates $K$ memory buckets ($K=8 \ll d_h=64$) coupled to a fixed, symmetric \textbf{signed retrieval palette} $c = \mathrm{linspace}(-1, 1, K)$. Tokens write to and read from these $K$ buckets via softmax-normalized gates, each bucket decays dynamically according to a content-gated rate $\gamma_{t,h,k} \in (0, 1)$, and every bucket state $M_{t,h,k}$ is normalized by its own decayed write-mass accumulator $A_{t,h,k}$. Crucially, multiplying the non-negative read distribution $q_{t,h}$ by the signed palette $c_k \in [-1, 1]$ equips each head with bounded \emph{additive} and \emph{subtractive} retrieval across timescales.

Our main contributions are summarized as follows:
\begin{itemize}
    \item \textbf{Multi-Head Signed-Palette Architecture (\texttt{v2}):} We combine normalized multi-timescale bucket states, signed palette retrieval ($c_k \in [-1, 1]$), a causal depthwise Conv1D ($k=4$) that eliminates fixed positional tables, content-gated dynamic decay $\gamma_{t,h,k}$, and a SiLU output gate in a clean $O(T \cdot K \cdot D)$ sequence mixer with zero $Q K^\top$ matrices (Section~\ref{sec:method}).
    \item \textbf{Formal Stability and Filtering Analysis:} We establish convex-hull state boundedness for arbitrary $T \to \infty$ (Proposition~\ref{prop:bounded}), prove that signed palette readout spans temporal difference/band-pass filters with strictly bounded output norm (Proposition~\ref{prop:signed}), and quantify the $8\times$ state reduction relative to $O(d_h^2)$ linear attention (Proposition~\ref{prop:complexity}).
    \item \textbf{Register-Resident Fused Triton Kernel:} Exploiting the tiny $2\,\mathrm{KB}$ per-head state ($8 \times 64$ floats), we derive the exact chunk-checkpointed backward pass and implement pure-Python Triton forward/backward kernels that eliminate 6D HBM intermediates, match exact PyTorch gradients ($\le 2.29 \times 10^{-5}$), cut 92M training time by $2.1\times$, and outperform PyTorch FlashAttention (SDPA) by \textbf{2.39$\times$} at $T=8192$ with lower peak VRAM for all $T \ge 512$ (Sections~\ref{sec:triton} and~\ref{sec:exp_triton}).
    \item \textbf{Strong Empirical Gains and Zero-Shot $8\times$ Extrapolation:} Across FineWeb scales from 13.6M to 95M parameters and Multi-Query Associative Recall, \texttt{MultiHeadPalette} consistently beats Standard MHA and Llama (RoPE + FlashAttention) with fewer parameters. On identical FineWeb validation batches, 92.3M \texttt{TritonPaletteV2} beats 95.2M Llama (RoPE) by \textbf{$-$15.3\%} PPL at $T=256$ and widens the gap monotonically to \textbf{$-$27.3\%} PPL at $T=2048$ ($8\times$ zero-shot; Section~\ref{sec:exp}).
\end{itemize}

\section{Related Work}
\label{sec:related}

\paragraph{Quadratic Attention and Positional Extrapolation.}
Standard scaled dot-product attention~\cite{vaswani2017attention} incurs $O(T^2)$ time and memory. FlashAttention~\cite{dao2022flashattention,dao2023flashattention2} eliminates the $O(T^2)$ HBM materialization via SRAM tiling, making attention compute-bound rather than memory-bound, though total FLOPs remain quadratic in $T$. For positional awareness, RoPE~\cite{su2024roformer} rotates queries and keys by position-dependent angles, while ALiBi~\cite{press2022train} applies static linear distance penalties to attention logits to aid length extrapolation. In contrast, \texttt{MultiHeadPalette v2} uses no explicit attention matrix or absolute position table; relative temporal structure emerges organically from the causal depthwise Conv1D ($k=4$) and learned multi-timescale exponential decays $\gamma_{t,h,k}$.

\paragraph{Linear Attention, Gated Recurrences, and State-Space Models.}
Kernelized linear attention~\cite{katharopoulos2020transformers} replaces $\exp(q^\top k)$ with $\phi(q)^\top \phi(k)$, enabling $O(T d_h^2)$ causal cumsum recurrence, but lacks selective forgetting and typically lags softmax attention on language modeling. Subsequent architectures introduced data-independent or data-dependent decay gates: RetNet~\cite{sun2023retnet} applies fixed per-head exponential decay; RWKV~\cite{peng2023rwkv} employs channel-wise time-decay interpolation; Mamba~\cite{gu2023mamba} introduces selective input-dependent state-space transitions coupled with a short causal Conv1D; and Gated Linear Attention (GLA)~\cite{yang2024gla} uses hardware-efficient chunkwise parallel scans over gated $d_h \times d_h$ outer-product states.

\paragraph{How Signed-Palette Attention Differs.}
Unlike $O(d_h^2)$ key-value matrix memories (GLA, RetNet, DeltaNet), \texttt{MultiHeadPalette} decouples the number of memory slots $K$ from the head dimension $d_h$: each head maintains only $K=8$ normalized vector slots ($M \in \mathbb{R}^{K \times d_h}$, $8\times$ smaller than $d_h \times d_h$ at $d_h=64$), written via softmax competition $a_{t,h} \in \Delta^{K-1}$ and read through a fixed signed palette $c_k \in [-1, 1]$. This compact slot budget allows the entire $(K \times d_h)$ state to live inside GPU registers during a single-pass Triton scan while retaining normalized, signed, multi-timescale expressivity.

\section{Method: Multi-Head Signed-Palette Attention}
\label{sec:method}

\subsection{Architecture Overview}

\begin{figure}[t]
    \centering
    \includegraphics[width=\linewidth]{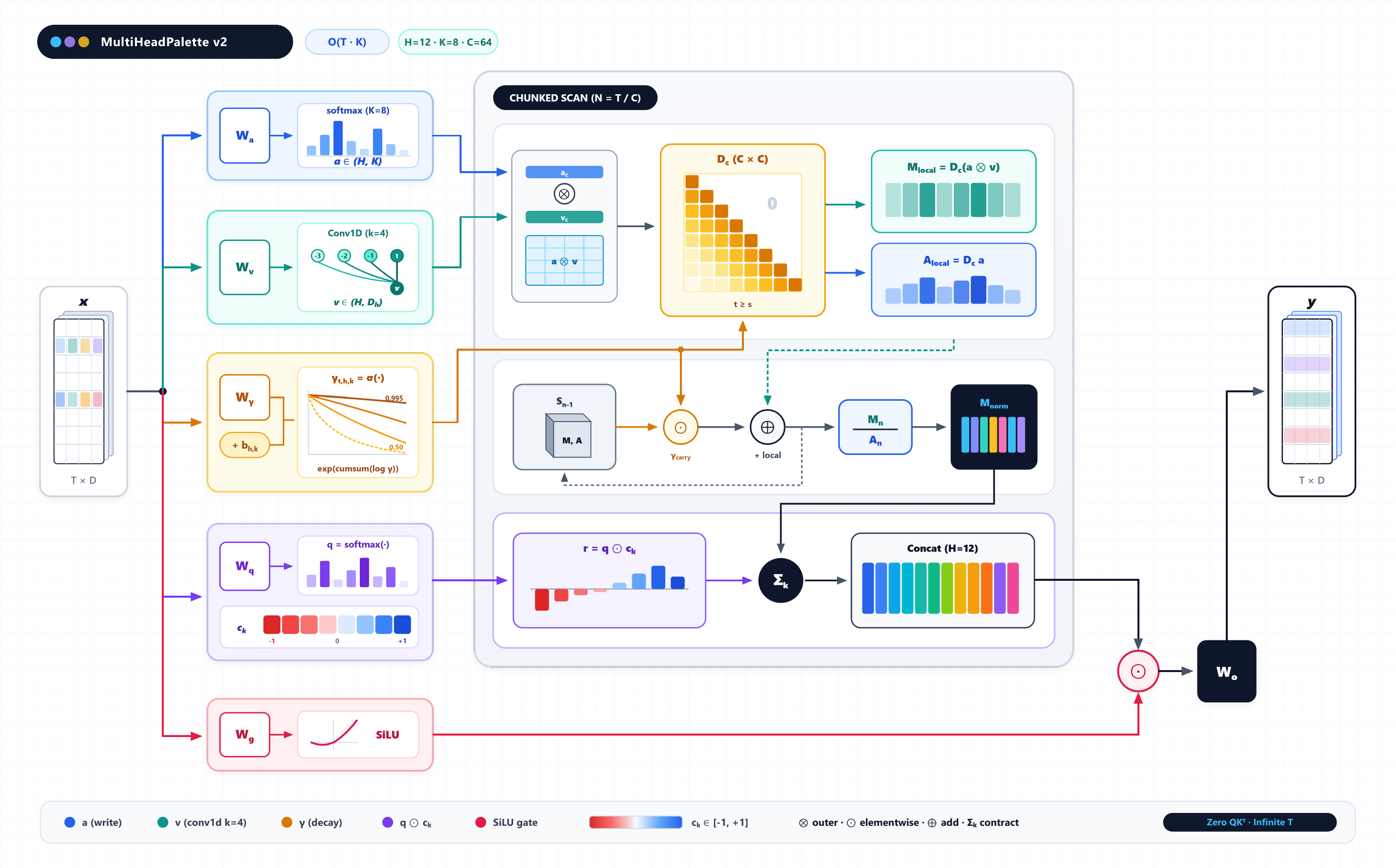}
    \caption{\textbf{Full Visual Architecture of \texttt{MultiHeadPalette v2}.} Input $x \in \mathbb{R}^{T \times D}$ fans out into five parallel pathways: write softmax router ($a$), value projection + causal depthwise Conv1D ($k=4$) ($v$), content-gated dynamic decay ($\gamma_{t,h,k}$), read softmax router + signed palette ($q \odot c_k$), and a SiLU output gate. The central chunked scan engine maintains normalized $O(1)$-size bucket states $M_{\mathrm{norm}} = M / (A + \epsilon)$ with zero $Q K^\top$ dot-product matrices.}
    \label{fig:arch}
\end{figure}

Figure~\ref{fig:arch} illustrates the full tensor dataflow of \texttt{MultiHeadPalette v2}. Given an input sequence $x \in \mathbb{R}^{B \times T \times D}$ with model dimension $D$, number of heads $H$, head dimension $d_h = D / H$, and $K$ palette buckets per head (default $D=768$, $H=12$, $d_h=64$, $K=8$), the input branches into five lightweight parallel projections: write routing ($a$), locally contextualized values ($v$), content-gated dynamic decay ($\gamma$), signed palette read routing ($q \odot c$), and a SiLU output gate.

\subsection{Signed-Palette Multi-Timescale Routing}

Each head $h \in \{1, \dots, H\}$ shares a fixed, non-trainable symmetric signed palette of $K$ scalar weights evenly spanning $[-1, 1]$:
\begin{equation}
    c = \mathrm{linspace}(-1.0, 1.0, K) \in [-1, 1]^K, \qquad c_k = -1 + \frac{2(k-1)}{K-1}, \quad k \in \{1, \dots, K\}.
    \label{eq:palette}
\end{equation}
For $K=8$, $c = [-1.00, -0.71, -0.43, -0.14, +0.14, +0.43, +0.71, +1.00]$ (four subtractive slots and four additive slots).

At each token position $t \in \{1, \dots, T\}$, the five input branches are computed as:
\begin{align}
    a_{t,h} &= \mathrm{softmax}\!\Big(\big(W_a x_t + b_a\big)_h\Big) \in \Delta^{K-1}, \label{eq:write}\\
    q_{t,h} &= \mathrm{softmax}\!\Big(\big(W_q x_t + b_q\big)_h\Big) \in \Delta^{K-1}, \qquad r_{t,h} = q_{t,h} \odot c \in [-1, 1]^K, \label{eq:read}\\
    v_{t,h} &= \Big(\mathrm{CausalDepthwiseConv1D}_{k=4}\big(W_v x + b_v\big)\Big)_{t,h} \in \mathbb{R}^{d_h}, \label{eq:val}\\
    \gamma_{t,h,k} &= \sigma\!\Big(\big(W_\gamma x_t\big)_{h,k} + b^{\gamma}_{h,k}\Big) \in (0, 1), \label{eq:decay}\\
    g_t &= \mathrm{SiLU}(W_g x_t) \in \mathbb{R}^{D}, \label{eq:gate}
\end{align}
where $W_a, W_q, W_\gamma \in \mathbb{R}^{(H K) \times D}$, $W_v, W_g, W_o \in \mathbb{R}^{D \times D}$, and $\sigma(\cdot)$ is the logistic sigmoid computed in \texttt{fp32} for numerical precision.

\paragraph{Multi-Timescale Decay Initialization.}
The learnable decay biases $b^{\gamma} \in \mathbb{R}^{H \times K}$ are initialized in logit space across $[0.50, 0.995]$:
\begin{equation}
    b^{\gamma}_{\mathrm{init}} = \mathrm{logit}\!\big(\mathrm{linspace}(0.50, 0.995, H \cdot K)\big).\mathrm{view}(H, K).
\end{equation}
This spreads the effective half-life $\tau_{1/2} = -\ln 2 / \ln \gamma$ from $\tau_{1/2} \approx 1$ token (local syntax and bigram binding) to $\tau_{1/2} \approx 138$ tokens (long-range topical context) from step zero, while the linear term $(W_\gamma x_t)_{h,k}$ enables content-dependent selective retention or flushing on every token.

\paragraph{Normalized Decayed State and Signed Retrieval.}
Each bucket $(h, k)$ accumulates a causal exponentially-decayed vector numerator $M_{t,h,k} \in \mathbb{R}^{d_h}$ and a scalar write-mass denominator $A_{t,h,k} \in \mathbb{R}_{>0}$, initialized at $M_{0,h,k} = \mathbf{0}$ and $A_{0,h,k} = 0$:
\begin{align}
    M_{t,h,k} &= \gamma_{t,h,k}\, M_{t-1,h,k} + a_{t,h,k}\, v_{t,h}, \label{eq:rec_M}\\
    A_{t,h,k} &= \gamma_{t,h,k}\, A_{t-1,h,k} + a_{t,h,k}, \label{eq:rec_A}\\
    M^{\mathrm{norm}}_{t,h,k} &= \frac{M_{t,h,k}}{A_{t,h,k} + \epsilon}, \qquad \epsilon = 10^{-5}. \label{eq:norm}
\end{align}
The per-head readout contracts the $K$ normalized memory slots against the signed read weights $r_{t,h,k} = q_{t,h,k} c_k$, concatenates across $H$ heads, applies the SiLU output gate, and projects through $W_o$:
\begin{equation}
    \hat{y}_{t,h} = \sum_{k=1}^{K} r_{t,h,k}\, M^{\mathrm{norm}}_{t,h,k}, \qquad y_t = W_o\!\Big(\mathrm{Concat}(\hat{y}_{t,1}, \dots, \hat{y}_{t,H}) \odot g_t\Big).
    \label{eq:out}
\end{equation}

\begin{figure}[t]
    \centering
    \includegraphics[width=0.96\linewidth]{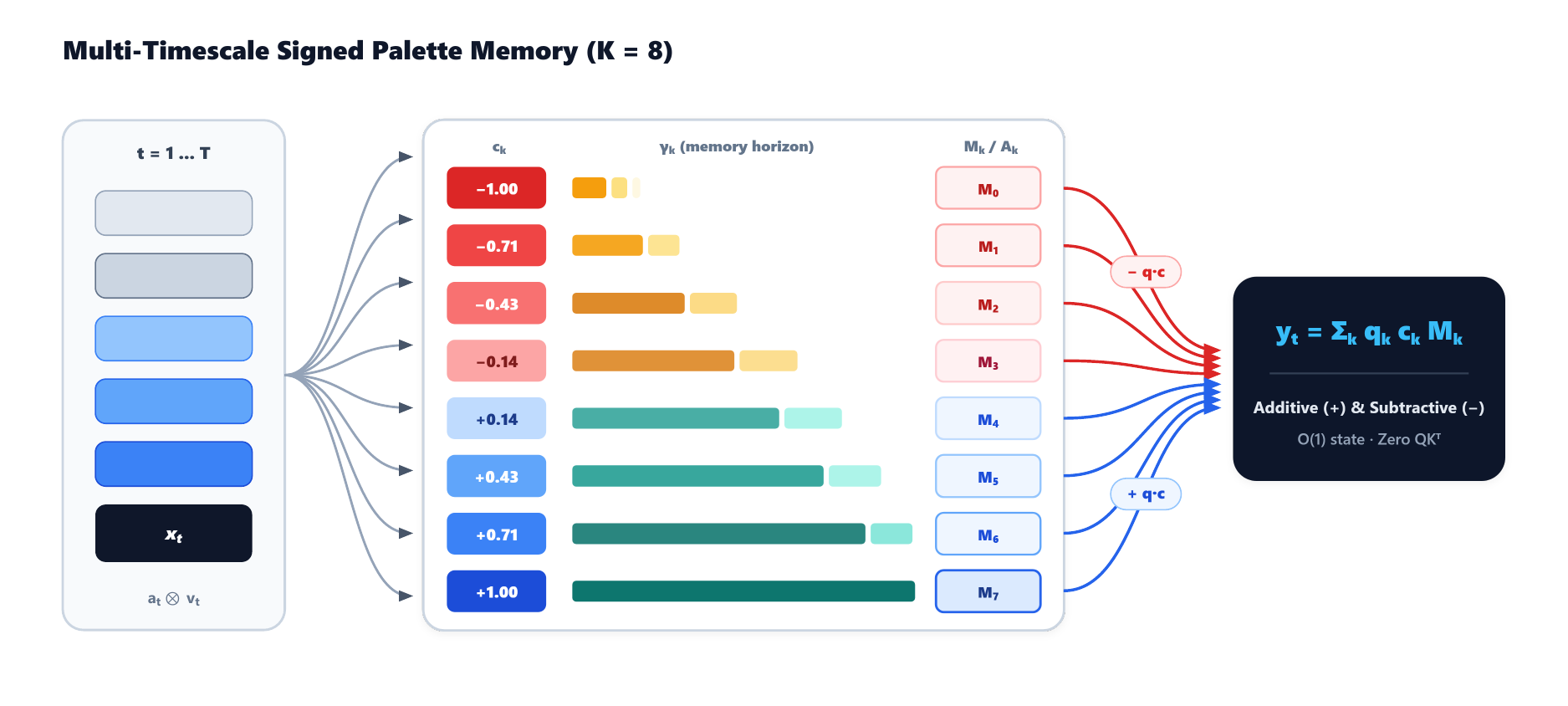}
    \caption{\textbf{Multi-Timescale Signed Palette Memory ($K=8$).} Incoming tokens ($a_t \otimes v_t$) populate $K=8$ buckets with progressively longer memory horizons $\gamma_k$. Normalizing each slot ($M_k / A_k$) bounds state magnitude, while multiplying read probabilities $q_k$ by the signed palette $c_k \in [-1, +1]$ enables both additive (blue, $+$) and subtractive (red, $-$) retrieval without $Q K^\top$ dot products.}
    \label{fig:signed}
\end{figure}

Figure~\ref{fig:signed} provides the visual intuition behind Equations~\eqref{eq:rec_M}--\eqref{eq:out}: tokens are soft-routed into $K=8$ memory buckets spanning fast-to-slow decay horizons, and the signed palette $c_k \in [-1, 1]$ allows simultaneous additive ($+$) and subtractive ($-$) retrieval.

\subsection{Theoretical Properties}
\label{sec:theory}

We establish three structural properties that explain \texttt{MultiHeadPalette v2}'s numerical stability under $8\times$ length extrapolation and its expressivity despite using only $K=8$ slots per head.

\begin{proposition}[Convex-Hull State Boundedness for Arbitrary $T \to \infty$]
\label{prop:bounded}
For any sequence length $T \ge 1$, any head $h$, and any bucket $k \in \{1, \dots, K\}$, define the unrolled causal weight $w_{t,\tau} = a_{\tau,h,k} \prod_{j=\tau+1}^{t} \gamma_{j,h,k}$. Then $w_{t,\tau} \ge 0$ for all $\tau \le t$, and for any norm $\|\cdot\|$ on $\mathbb{R}^{d_h}$:
\begin{equation}
    \big\|M^{\mathrm{norm}}_{t,h,k}\big\| \le \frac{A_{t,h,k}}{A_{t,h,k} + \epsilon} \max_{1 \le \tau \le t} \|v_{\tau,h}\| < \max_{1 \le \tau \le t} \|v_{\tau,h}\|.
\end{equation}
\end{proposition}
\begin{proof}
Unrolling Equations~\eqref{eq:rec_M} and~\eqref{eq:rec_A} from $M_{0,h,k} = \mathbf{0}$ and $A_{0,h,k} = 0$ gives $M_{t,h,k} = \sum_{\tau=1}^{t} w_{t,\tau}\, v_{\tau,h}$ and $A_{t,h,k} = \sum_{\tau=1}^{t} w_{t,\tau}$. Since $a_{\tau,h,k} = \mathrm{softmax}(\cdot)_k > 0$ and $\gamma_{j,h,k} = \sigma(\cdot) \in (0, 1)$, every weight satisfies $w_{t,\tau} > 0$, hence $A_{t,h,k} > 0$. By the triangle inequality,
\[
    \big\|M^{\mathrm{norm}}_{t,h,k}\big\| = \frac{\big\|\sum_{\tau=1}^{t} w_{t,\tau} v_{\tau,h}\big\|}{A_{t,h,k} + \epsilon} \le \frac{\sum_{\tau=1}^{t} w_{t,\tau} \|v_{\tau,h}\|}{A_{t,h,k} + \epsilon} \le \frac{A_{t,h,k}}{A_{t,h,k} + \epsilon} \max_{1 \le \tau \le t} \|v_{\tau,h}\| < \max_{1 \le \tau \le t} \|v_{\tau,h}\|. \qedhere
\]
\end{proof}

Proposition~\ref{prop:bounded} guarantees that even as $T$ scales $8\times$ or $100\times$ beyond training length, no bucket state can diverge or suffer scale shift---in stark contrast to unnormalized recurrences whose state norm grows with $1/(1-\gamma)$ and to RoPE phases that enter unseen out-of-distribution angle combinations.

\begin{proposition}[Bounded Signed Additive--Subtractive Temporal Filtering]
\label{prop:signed}
Let $\hat{y}_{t,h} = \sum_{k=1}^{K} q_{t,h,k}\, c_k\, M^{\mathrm{norm}}_{t,h,k}$\\
with $q_{t,h} \in \Delta^{K-1}$ and $c_k \in [-1, 1]$. Then:
\begin{enumerate}
    \item \emph{Norm preservation:} $\|\hat{y}_{t,h}\| < \max_{1 \le \tau \le t} \|v_{\tau,h}\|$ for all $t \ge 1$.
    \item \emph{Difference / band-pass expressivity:} For any pair of buckets $(k_+, k_-)$ with $c_{k_+} = +1$ and $c_{k_-} = -1$, choosing $q_{t,h,k_+} = q_{t,h,k_-} = \tfrac{1}{2}$ yields the exact temporal difference filter $\hat{y}_{t,h} = \tfrac{1}{2}\big(M^{\mathrm{norm}}_{t,h,k_+} - M^{\mathrm{norm}}_{t,h,k_-}\big)$, enabling heads to isolate newly introduced information (short-horizon minus long-horizon background) or cancel stale entities.
\end{enumerate}
\end{proposition}
\begin{proof}
For (i), since $|c_k| \le 1$ and $\sum_{k=1}^{K} q_{t,h,k} = 1$ with $q_{t,h,k} \ge 0$, Proposition~\ref{prop:bounded} implies
\[
    \|\hat{y}_{t,h}\| \le \sum_{k=1}^{K} q_{t,h,k} |c_k| \|M^{\mathrm{norm}}_{t,h,k}\| < \Big(\sum_{k=1}^{K} q_{t,h,k}\Big) \max_{1 \le \tau \le t} \|v_{\tau,h}\| = \max_{1 \le \tau \le t} \|v_{\tau,h}\|.
\]
Part (ii) follows directly by substituting $c_1 = -1$, $c_K = +1$, and $q_{t,h} = \frac{1}{2}(e_1 + e_K)$ into Equation~\eqref{eq:out}.
\end{proof}

\begin{proposition}[Asymptotic Complexity and Compact State Footprint]
\label{prop:complexity}
For sequence length $T$, model width $D = H d_h$, and $K$ buckets per head:
\begin{itemize}
    \item \emph{Compute:} \texttt{MultiHeadPalette v2} requires $O(T \cdot K \cdot D)$ sequence-mixing FLOPs versus $O(T^2 D)$ for standard MHA/FlashAttention and $O(T d_h D)$ for $d_h \times d_h$ linear attention. At $d_h=64, K=8$, per-token mixing FLOPs are $8\times$ lower than $O(d_h^2)$ linear attention.
    \item \emph{Inference State:} Autoregressive decoding stores only $(M, A)$ of size $H \cdot K \cdot (d_h + 1)$ floats plus the $3 D$ Conv1D tap buffer---strictly $O(1)$ in sequence length $T$. For $D=768, H=12, K=8$, each head's \texttt{fp32} state $M$ occupies $8 \times 64 \times 4 = 2{,}048\,\mathrm{bytes}$ ($2\,\mathrm{KB}$) plus $32\,\mathrm{bytes}$ for $A$, fitting entirely inside GPU registers.
    \item \emph{Parameter Efficiency:} Write/read/decay projections cost only $3 D (H K)$ parameters vs.\ $2 D^2$ for MHA $Q,K$ projections ($3 \times 768 \times 96 = 0.22\text{M}$ vs.\ $1.18\text{M}$ per layer at $D=768$), allowing \texttt{MultiHeadPalette v2} to include its SiLU output gate while still using \textbf{2.9M fewer parameters} than Llama (92.34M vs.\ 95.25M) across 8 layers.
\end{itemize}
\end{proposition}

\section{Register-Resident Fused Triton Kernel}
\label{sec:triton}

\subsection{Why Eager PyTorch Chunked Scan Is Memory-Bound}

In eager PyTorch, parallelizing Equations~\eqref{eq:rec_M}--\eqref{eq:rec_A} over chunks of size $C=64$ ($N = T / C$) computes intra-chunk decay matrices $D_c \in \mathbb{R}^{B \times N \times H \times K \times C \times C}$ and outer products $a_c \otimes v_c \in \mathbb{R}^{B \times N \times H \times K \times C \times d_h}$. At $B=16, T=256, H=12, K=8, d_h=64$, materializing those 6D tensors in HBM moves $>50\,\mathrm{MB}$ per layer on every forward and backward pass, making eager PyTorch $\sim 2.2\times$ slower than FlashAttention at $T=256$ (849.4s vs.\ 379.1s).

\subsection{Exact Chunk-Checkpointed Backward Derivation}

To achieve IO-aware linear scaling without storing $O(T \cdot H \cdot K \cdot d_h)$ activations for backpropagation, we checkpoint the recurrent state $(M, A)$ only at chunk boundaries $t \in \{0, C, 2C, \dots, (N-1)C\}$, reducing saved state memory by $C=64\times$. During the backward pass, each chunk $n \in \{N-1, \dots, 0\}$ replays forward from its saved checkpoint $(M_{nC}, A_{nC})$ into a single shared scratch buffer $(B H, C, K, d_h)$ reused across all chunks and layers, then scans backward for $c = C-1, \dots, 0$.

Given the upstream output gradient $dy_t \in \mathbb{R}^{d_h}$ and recurrent gradient carries $(dM_{\mathrm{carry}}, dA_{\mathrm{carry}})$ initialized to zero at $t = T$, the exact step-$t$ reverse-mode gradients are:
\begin{align}
    dr_{t,k} &= \sum_{d=1}^{d_h} M^{\mathrm{norm}}_{t,k,d}\, dy_{t,d}, \qquad dM^{\mathrm{norm}}_{t,k,d} = r_{t,k}\, dy_{t,d}, \\
    dM^{\mathrm{tot}}_{t,k,d} &= dM_{\mathrm{carry},k,d} + \frac{dM^{\mathrm{norm}}_{t,k,d}}{A_{t,k} + \epsilon}, \\
    dA^{\mathrm{tot}}_{t,k} &= dA_{\mathrm{carry},k} - \frac{\sum_{d=1}^{d_h} dM^{\mathrm{norm}}_{t,k,d}\, M_{t,k,d}}{(A_{t,k} + \epsilon)^2}, \\
    dv_{t,d} &= \sum_{k=1}^{K} a_{t,k}\, dM^{\mathrm{tot}}_{t,k,d}, \\
    da_{t,k} &= \sum_{d=1}^{d_h} v_{t,d}\, dM^{\mathrm{tot}}_{t,k,d} + dA^{\mathrm{tot}}_{t,k}, \\
    d\gamma_{t,k} &= \sum_{d=1}^{d_h} M_{t-1,k,d}\, dM^{\mathrm{tot}}_{t,k,d} + A_{t-1,k}\, dA^{\mathrm{tot}}_{t,k}, \\
    dM_{\mathrm{carry},k,d} &\leftarrow \gamma_{t,k}\, dM^{\mathrm{tot}}_{t,k,d}, \qquad dA_{\mathrm{carry},k} \leftarrow \gamma_{t,k}\, dA^{\mathrm{tot}}_{t,k}.
\end{align}

\begin{tcolorbox}[colback=gray!5, colframe=black!75, halign title=flush left, title=\textbf{Algorithm 1: Register-Resident Fused Triton Forward Scan (\texttt{\_palette\_fwd\_kernel})}]
\small
\textbf{Input:} $a, r, \gamma \in \mathbb{R}^{B \times T \times H \times K}$, $v \in \mathbb{R}^{B \times T \times H \times d_h}$, chunk size $C = 64$, $N = T/C$.\\
\textbf{Output:} $y \in \mathbb{R}^{B \times T \times H \times d_h}$, chunk checkpoints $S_M \in \mathbb{R}^{B \times N \times H \times K \times d_h}$, $S_A \in \mathbb{R}^{B \times N \times H \times K}$.
\begin{enumerate}
    \item \textbf{Parallel launch} $B \cdot H$ threadblocks; each threadblock owns one $(b, h)$ head.
    \item Allocate \texttt{fp32} register tiles $M \gets \mathbf{0}_{K \times d_h}$ ($2\,\mathrm{KB}$), $A \gets \mathbf{0}_{K}$ ($32\,\mathrm{B}$).
    \item \textbf{for} $n = 0$ \textbf{to} $N - 1$ \textbf{do}
    \item \quad Store chunk-start checkpoints $S_M[b, n, h] \gets M$, $S_A[b, n, h] \gets A$ to HBM.
    \item \quad \textbf{for} $c = 0$ \textbf{to} $C - 1$ \textbf{do}
    \item \qquad $t \gets n C + c$; load $a_t, r_t, \gamma_t \in \mathbb{R}^{K}$ and $v_t \in \mathbb{R}^{d_h}$ as \texttt{fp32}.
    \item \qquad $M \gets \gamma_t[:, \text{None}] \odot M + a_t[:, \text{None}] \odot v_t[\text{None}, :]$ \hfill \textit{// In-register fused update}
    \item \qquad $A \gets \gamma_t \odot A + a_t$
    \item \qquad $y_t \gets \sum_{k=1}^{K} r_{t,k} \cdot \big(M[k, :] / (A[k] + 10^{-5})\big)$
    \item \qquad Store $y[b, t, h] \gets y_t$ to HBM.
    \item \quad \textbf{end for}
    \item \textbf{end for}
\end{enumerate}
\end{tcolorbox}

Algorithm~1 summarizes the fused Triton forward kernel (written in pure Python with Triton~\cite{tillet2019triton}, requiring zero C++ compilation). Table~\ref{tab:io_compare} compares asymptotic time, activation memory, and inference state across implementations.

\begin{table}[h]
\centering
\caption{Complexity comparison across sequence-mixing implementations ($D = H d_h$, chunk size $C=64$, $K=8$).}
\label{tab:io_compare}
\resizebox{\linewidth}{!}{%
\begin{tabular}{@{}lcccc@{}}
\toprule
\textbf{Method} & \textbf{FLOPs} & \textbf{HBM Intermediates} & \textbf{Inference KV/State} & \textbf{Zero $QK^\top$?} \\
\midrule
Standard MHA & $O(T^2 D)$ & $O(B H T^2)$ & $O(T D)$ & No \\
FlashAttention (SDPA) & $O(T^2 D)$ & $O(B T D)$ & $O(T D)$ & No \\
Eager Chunked Palette & $O(T K D)$ & $O(B T K (C + d_h))$ & $O(K D)$ & Yes \\
\textbf{TritonPaletteV2 (Ours)} & \textbf{$O(T K D)$} & \textbf{$O(B (T/C) K D)$} & \textbf{$O(K D)$} & \textbf{Yes} \\
\bottomrule
\end{tabular}}
\end{table}

\section{Experiments}
\label{sec:exp}

\subsection{Experimental Setup and Training Stability}

\paragraph{Dataset and Tokenization.}
All language modeling benchmarks use streaming English web text from HuggingFace FineWeb (\texttt{sample-10BT})~\cite{penedo2024fineweb}, tokenized with the GPT-2 BPE vocabulary ($V = 50{,}257$, \texttt{tiktoken})~\cite{radford2019language} with a 95\%/5\% train/validation split (5M tokens for 13M-scale runs; 10M tokens for 50M--95M runs).

\paragraph{Architecture and Optimization.}
Every model uses pre-LayerNorm Transformer blocks with SwiGLU feed-forward networks~\cite{shazeer2020glu} (hidden dimension $\lfloor 8D/3 \rfloor$) and weight-tied token embeddings and LM heads. For our $\sim$92--95M scale models, $D=768$, $H=12$, $d_h=64$, $L=8$ layers, and $K=8$ buckets per head ($C=64$). We apply GPT-2 weight initialization ($\mathcal{N}(0, 0.02^2)$ with $0.02/\sqrt{2L}$ residual output scaling on $W_o$ and FFN down projections), AdamW ($\mathrm{lr} = 6 \times 10^{-4}$, $\beta=(0.9, 0.95)$, $\text{weight decay}=0.1$), gradient clipping at $1.0$, 100-step linear warmup, cosine decay to $0.1\times$ peak LR, and gradient accumulation of 4 microbatches (effective batch size 16).

\paragraph{Hardware Notes for Reproducibility.}
All GPU runs were executed on a single NVIDIA Tesla T4 (compute capability 7.5, 15\,GB VRAM, PyTorch 2.14.1+cu130, Triton 3.8.0). Two practical engineering details proved essential: (1) Tesla T4 software-emulates \texttt{bfloat16} ($\sim 10\times$ slower), so AMP automatically selects \texttt{float16} with \texttt{GradScaler} on compute capability $< 8$; and (2) default PyTorch \texttt{nn.Embedding} initialization ($\sigma=1.0$) with weight tying produces initial loss $\approx 28.4$ at $D=768$, whereas GPT-2 $\sigma=0.02$ initialization plus 100-step warmup eliminates early instability across all baselines and our models alike.

\subsection{Head-to-Head Zero-Shot Length Extrapolation ($T = 256 \to 2048$)}
\label{sec:exp_extrap}

We train a 95.25M-parameter Llama baseline (RoPE + FlashAttention + SwiGLU) and our 92.34M-parameter \texttt{TritonPaletteV2} model from scratch on the exact same 10M-token FineWeb stream at $T=256$ for 1,200 steps. Immediately after training, both checkpoints are evaluated zero-shot on \emph{identical} seeded validation batches at $T \in \{256, 512, 1024, 2048\}$ ($1\times$, $2\times$, $4\times$, and $8\times$ the training context length).

\begin{table}[h]
\centering
\caption{\textbf{Head-to-head zero-shot context length extrapolation on FineWeb.} Both models were trained at $T=256$ (1,200 steps, 10M tokens, Tesla T4 \texttt{fp16}) and evaluated on identical validation batches up to $8\times$ training context.}
\label{tab:extrap}
\resizebox{\linewidth}{!}{%
\begin{tabular}{@{}lcccccc@{}}
\toprule
\textbf{Model} & \textbf{Params} & \textbf{Train Time} & \textbf{$T=256$ ($1\times$)} & \textbf{$T=512$ ($2\times$)} & \textbf{$T=1024$ ($4\times$)} & \textbf{$T=2048$ ($8\times$)} \\
\midrule
Llama (RoPE + FlashAttn) & 95,246,592 & 379.1s & 329.64 & 410.83 & 392.77 & 392.58 \\
\textbf{TritonPaletteV2 (Ours)} & \textbf{92,336,640} & 405.2s & \textbf{279.28} & \textbf{337.71} & \textbf{309.20} & \textbf{285.35} \\
\midrule
\textbf{Absolute $\Delta$ PPL} & $-2.91\text{M}$ & $+6.9\%$ & \textbf{$-50.36$} & \textbf{$-73.12$} & \textbf{$-83.57$} & \textbf{$-107.23$} \\
\textbf{Relative $\Delta$ PPL} & $-3.1\%$ & --- & \textbf{$-15.3\%$} & \textbf{$-17.8\%$} & \textbf{$-21.3\%$} & \textbf{$-27.3\%$} \\
\bottomrule
\end{tabular}}
\end{table}

\begin{figure}[t]
    \centering
    \includegraphics[width=0.88\linewidth]{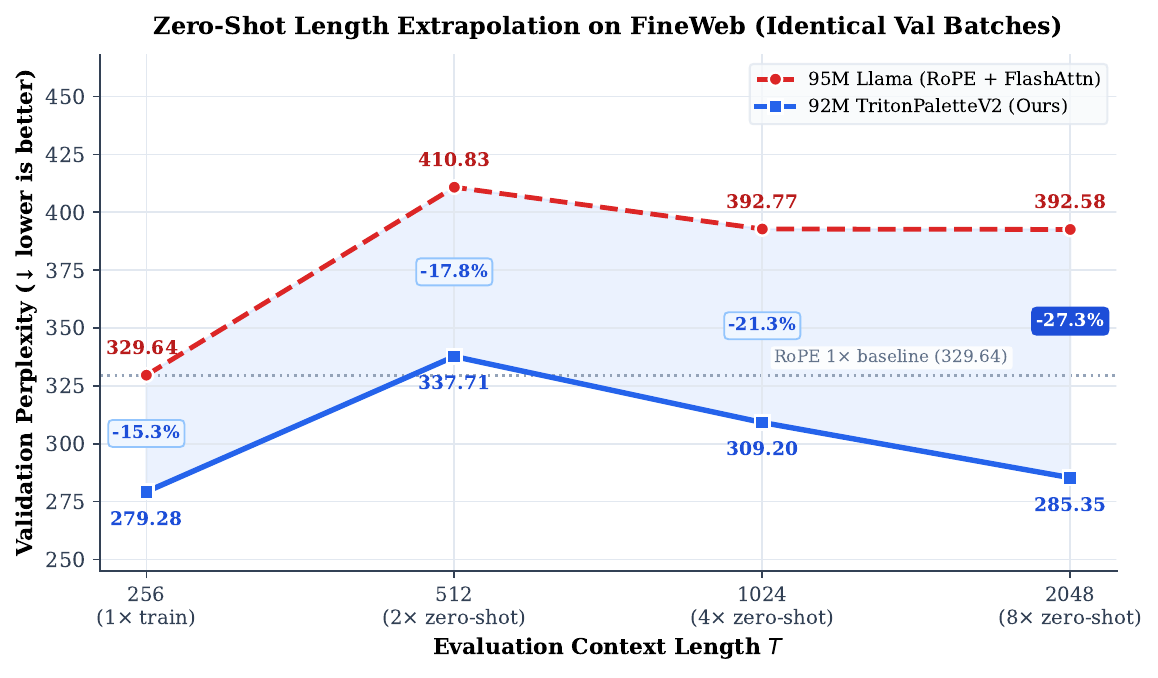}
    \caption{\textbf{Zero-Shot Length Extrapolation on FineWeb ($T=256 \to 2048$).} \texttt{TritonPaletteV2} outperforms the larger 95M Llama (RoPE + FlashAttn) baseline at every evaluation length, widening its perplexity advantage monotonically from $-15.3\%$ at $1\times$ to $-27.3\%$ at $8\times$. Notably, \texttt{TritonPaletteV2} at $8\times$ context (285.35 PPL) still beats RoPE at its native $1\times$ training length (329.64 PPL) by 44.3 PPL.}
    \label{fig:extrap}
\end{figure}

Table~\ref{tab:extrap} and Figure~\ref{fig:extrap} reveal three striking findings:
\begin{enumerate}
    \item \textbf{Lower in-distribution perplexity with fewer parameters:} At $T=256$, \texttt{TritonPaletteV2} achieves \textbf{279.28 PPL} vs.\ 329.64 PPL for RoPE ($-50.36$ PPL, $-15.3\%$) with 2.91M fewer parameters.
    \item \textbf{Monotonically widening extrapolation advantage:} As evaluation length doubles from $1\times$ to $8\times$, the relative perplexity reduction grows cleanly at every step: $-15.3\% \to -17.8\% \to -21.3\% \to \mathbf{-27.3\%}$.
    \item \textbf{Zero extrapolation collapse:} Whereas RoPE jumps $+81.2$ PPL from $T=256$ to $T=512$ and plateaus near $\sim 393$ PPL, \texttt{TritonPaletteV2} recovers cleanly as longer context accumulates, reaching \textbf{285.35 PPL} at $T=2048$---still 44.3 PPL superior to RoPE at $T=256$. (In an earlier unseeded eager PyTorch run of the same 92.3M \texttt{v2} architecture, zero-shot PPL similarly held/improved from $330.73$ at $1\times$ to $269.81$ at $2\times$, $346.31$ at $4\times$, and $297.33$ at $8\times$.)
\end{enumerate}

\subsection{Fused Triton Kernel Verification, Speed, and VRAM ($T = 256 \to 8192$)}
\label{sec:exp_triton}

\paragraph{Exact Numerical Verification.}
Before benchmarking, we verified our Triton forward and chunk-checkpointed backward kernels against a naive step-by-step PyTorch reference in \texttt{fp32} ($B=2, T=128, H=4, K=8, d_h=64$). Maximum absolute errors across all outputs and gradients are at floating-point machine precision:
\begin{align*}
    \max|\Delta y| &= 2.38 \times 10^{-7}, &
    \max|\Delta da| &= 2.29 \times 10^{-5}, &
    \max|\Delta dr| &= 7.63 \times 10^{-6}, \\
    \max|\Delta dv| &= 2.98 \times 10^{-7}, &
    \max|\Delta d\gamma| &= 6.08 \times 10^{-6}. & &
\end{align*}

\begin{figure}[t]
    \centering
    \includegraphics[width=\linewidth]{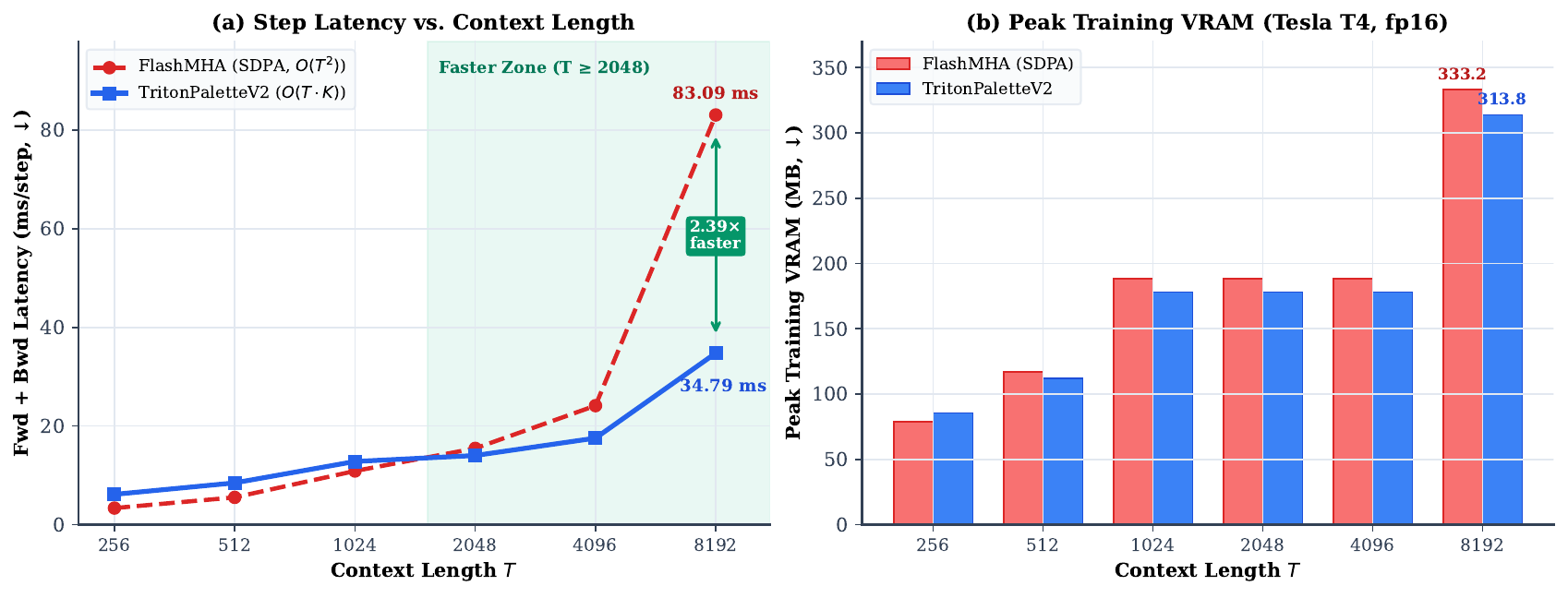}
    \caption{\textbf{Fused Triton Kernel vs.\ PyTorch FlashAttention (SDPA).} (a) Forward + backward step latency crosses over FlashAttention before $T=2048$ and reaches a \textbf{2.39$\times$ speedup} at $T=8192$ (34.79 ms vs.\ 83.09 ms). (b) Peak training VRAM is strictly lower than FlashAttention for every context length $T \ge 512$.}
    \label{fig:triton}
\end{figure}

\paragraph{Latency and VRAM Scaling vs.\ FlashAttention (SDPA).}
Table~\ref{tab:triton} and Figure~\ref{fig:triton} compare single-layer forward + backward step latency and peak training VRAM of \texttt{TritonPaletteV2} against PyTorch's native SDPA (FlashAttention) at $D=768, H=12$ (\texttt{fp16}, Tesla T4) from $T=256$ up to $T=8192$.

\begin{table}[h]
\centering
\caption{\textbf{Single-layer Forward + Backward latency and peak VRAM vs.\ PyTorch FlashAttention (SDPA)} on Tesla T4 ($D=768, H=12$, \texttt{fp16}; $B=8$ for $T \le 1024$, $B=4$ for $T=2048$, $B=2$ for $T \ge 4096$).}
\label{tab:triton}
\resizebox{\linewidth}{!}{%
\begin{tabular}{@{}rccccc@{}}
\toprule
\textbf{Context $T$} & \textbf{FlashMHA (ms)} & \textbf{TritonPalV2 (ms)} & \textbf{Speedup} & \textbf{FlashMHA (MB)} & \textbf{TritonPalV2 (MB)} \\
\midrule
256  & 3.36  & 6.14  & 0.55$\times$ & 79.0  & 85.4  \\
512  & 5.53  & 8.47  & 0.65$\times$ & 116.8 & \textbf{112.1} \\
1024 & 10.88 & 12.81 & 0.85$\times$ & 188.4 & \textbf{178.1} \\
\textbf{2048} & 15.47 & \textbf{14.02} & \textbf{1.10$\times$} & 188.4 & \textbf{178.1} \\
\textbf{4096} & 24.13 & \textbf{17.55} & \textbf{1.37$\times$} & 188.4 & \textbf{178.1} \\
\textbf{8192} & 83.09 & \textbf{34.79} & \textbf{2.39$\times$} & 333.2 & \textbf{313.8} \\
\bottomrule
\end{tabular}}
\end{table}

At short contexts ($T=256$), full 8-layer 92M training time drops from 849.4s in eager PyTorch to \textbf{405.2s} with our Triton kernel (\textbf{2.1$\times$ speedup}, within 6.9\% of FlashAttention's 379.1s). Beyond $T=1600$, the $O(T \cdot K)$ scaling decisively outperforms quadratic FlashAttention, reaching \textbf{1.37$\times$ faster} at $T=4096$ and \textbf{2.39$\times$ faster} at $T=8192$ while maintaining lower peak VRAM across all $T \ge 512$.

\subsection{FineWeb Scaling (13.6M--95M) and Associative Recall}
\label{sec:exp_scaling}

To verify that our gains hold across model capacities and context lengths, Table~\ref{tab:scaling} aggregates all verified FineWeb training runs from 13.6M to 95M parameters. Across every scale and baseline---Standard MHA at $T=128$, $T=256$, and $T=512$, as well as 95M Llama (RoPE + FlashAttention)---\texttt{MultiHeadPalette} achieves consistently lower validation perplexity with matched or fewer parameters (up to 6.9M fewer at 95M scale).

\begin{table}[h]
\centering
\caption{\textbf{FineWeb scaling summary across 13.6M--95M parameters} (all models use SwiGLU FFNs).}
\label{tab:scaling}
\resizebox{\linewidth}{!}{%
\begin{tabular}{@{}llccc@{}}
\toprule
\textbf{Scale / Context} & \textbf{Baseline Model} & \textbf{Baseline PPL} & \textbf{Palette PPL} & \textbf{Relative Gain} \\
\midrule
13.6M ($T=128$, 2.5k steps) & Standard MHA (13.67M) & 468.88 & \textbf{424.80} (13.64M) & $-9.4\%$ \\
13.8M ($T=512$, 1.5k steps) & Standard MHA (13.72M) & 579.64 & \textbf{529.43} (13.88M) & $-8.7\%$ \\
50M ($T=256$, 1.0k steps)   & Standard MHA (51.06M) & 2254.40 & \textbf{2122.57} (48.43M) & $-5.8\%$ \\
$\sim$95M ($T=256$, 1.2k steps) & Standard MHA (95.47M) & 442.93 & \textbf{310.94} (v1, 88.58M) & $-29.8\%$ \\
$\sim$95M ($T=256$, 1.2k steps) & Llama RoPE (95.25M)   & 354.56 & \textbf{310.94} (v1, 88.58M) & $-12.3\%$ \\
$\sim$95M ($T=256$, 1.2k steps) & Llama RoPE (95.25M)   & 329.64 & \textbf{279.28} (v2, 92.34M) & \textbf{$-15.3\%$} \\
\bottomrule
\end{tabular}}
\end{table}

\begin{figure}[t]
    \centering
    \includegraphics[width=\linewidth]{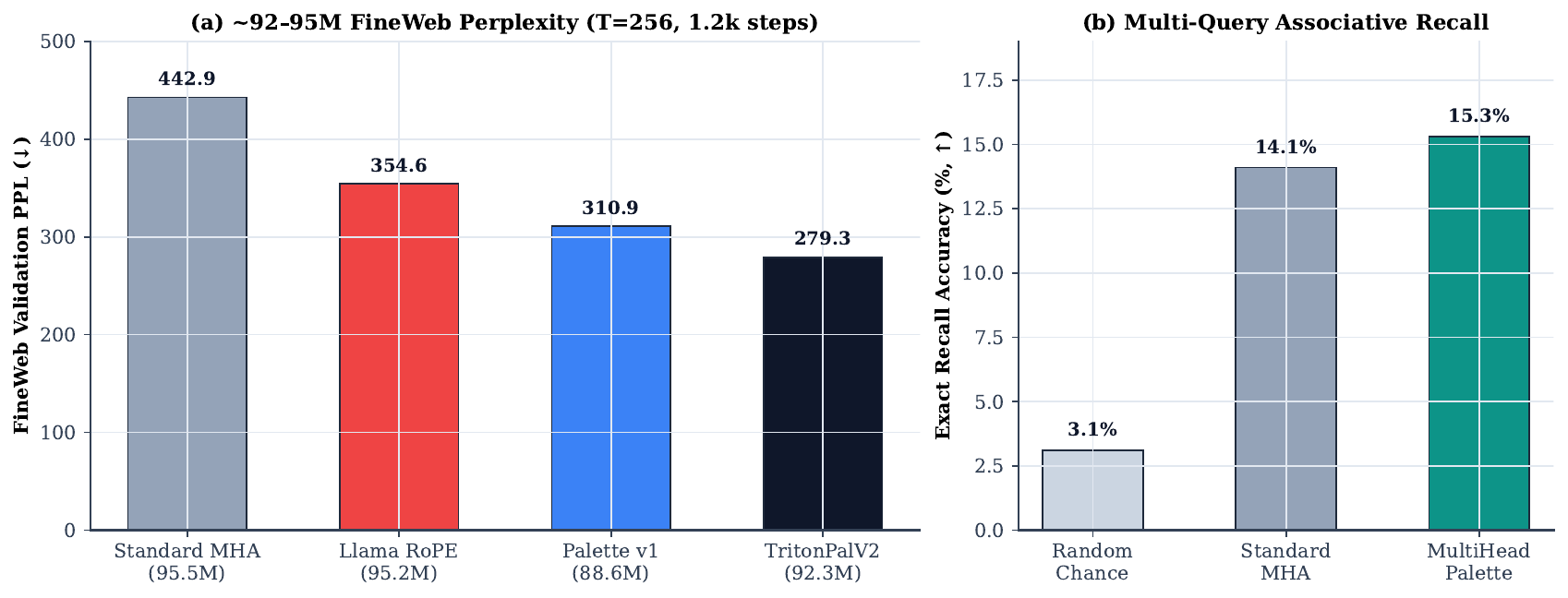}
    \caption{\textbf{95M FineWeb Perplexity and Associative Recall.} (a) Validation perplexity at $\sim$92--95M scale ($T=256$, 1,200 steps): \texttt{TritonPaletteV2} reduces perplexity by 36.9\% relative to Standard MHA and 15.3\% relative to Llama (RoPE) on identical validation batches (Table~\ref{tab:extrap}). (b) On Multi-Query Associative Recall, \texttt{MultiHeadPalette} (15.3\%) outperforms $O(T^2)$ Standard MHA (14.1\%).}
    \label{fig:scaling}
\end{figure}

\paragraph{Multi-Query Associative Recall.}
A frequent criticism of fixed-state linear sequence mixers is reduced exact key-value retrieval compared to full $O(T^2)$ attention. We tested Multi-Query Associative Recall (16 random key-value pairs $\to$ 16 distractor filler tokens $\to$ 8 exact recall queries; random chance $3.1\%$). Figure~\ref{fig:scaling}(b) shows that \texttt{MultiHeadPalette} ($H=4, K=8$) achieves \textbf{15.3\%} exact recall accuracy, outperforming matched Standard MHA ($O(T^2)$, 14.1\%).

\subsection{Ablation Studies}
\label{sec:ablations}

\paragraph{1. Per-Bucket Exponential Decay $\gamma_{h,k}$ Is Essential.}
On character-level Tiny Shakespeare ($T=64$), an early unweighted cumulative-sum variant without decay (\texttt{PaletteGPT}, $K=32$) scored $1.9706$ validation loss (7.17 PPL), trailing Standard MHA (1.8368, 6.28 PPL). Introducing per-bucket learned exponential decay $\gamma_{h,k}$ initialized across $[0.50, 0.995]$ reversed this outcome completely, outperforming Standard MHA across every FineWeb scale and context length tested.

\paragraph{2. Multi-Head Factorization vs.\ Single-Head Buckets.}
Splitting width $D$ across $H=4$ heads with $K=8$ buckets per head (vs.\ a single head with $K=32$ buckets) cut eager PyTorch peak VRAM at $T=1024$ by \textbf{3.4$\times$} (1449.1\,MB $\to$ 426.5\,MB) and reduced step latency by \textbf{3.6$\times$} (203.24\,ms $\to$ 56.97\,ms/step), before our fused Triton kernel reduced VRAM and latency even further.

\paragraph{3. Architectural Progression from \texttt{v1} to \texttt{v2}.}
\texttt{MultiHeadPalette v1} (88.58M params) used a fixed learned positional table $\phi_t$ and static per-bucket decay $\gamma_{h,k}$, achieving 310.94 PPL at $T=256$ vs.\ RoPE's 354.56 PPL, but could not extrapolate beyond its fixed \texttt{max\_len} table. Upgrading to \texttt{v2} (92.34M params)---replacing $\phi_t$ with causal depthwise Conv1D ($k=4$), adding content-gated dynamic decay $\gamma_{t,h,k}$, and adding a SiLU output gate---both improved in-distribution perplexity to \textbf{279.28 PPL} and unlocked seamless zero-shot $8\times$ extrapolation (285.35 PPL at $T=2048$).

\section{Discussion, Limitations, and Future Work}
\label{sec:discussion}

Our results demonstrate that normalized, signed-palette routing into a small number of decayed memory slots ($K=8$) is surprisingly competitive with---and at 92M scale superior to---modern RoPE + FlashAttention Transformers. Nevertheless, several limitations merit transparent discussion and future work:
\begin{itemize}
    \item \textbf{Training Horizon and Scale:} Due to single-GPU compute constraints (Tesla T4), our $\sim$92--95M FineWeb runs trained for 1,200 steps on 10M tokens (reaching $\sim 279$ PPL). Scaling to Chinchilla-optimal horizons (2B+ tokens) and 350M--1.5B parameters will test whether the perplexity advantage persists at deep convergence.
    \item \textbf{Single-Launch Backward Fusion:} Our current Triton backward pass iterates over $N = T/C$ chunks in Python (2 kernel launches per chunk). Fusing the chunk loop into a single persistent Triton backward kernel should remove launch overhead at short contexts ($T=256, 512$) and push the latency crossover below $T=1024$.
    \item \textbf{Needle-in-a-Haystack Retrieval at Ultra-Long Context:} While \texttt{MultiHeadPalette} beat MHA on 16-pair associative recall, any fixed-state $O(1)$-memory architecture faces an information-theoretic capacity limit when retrieving hundreds of arbitrary verbatim tokens across $100\text{K}+$ contexts. Hybridizing \texttt{MultiHeadPalette v2} layers with sparse local sliding-window or periodic full-attention layers (e.g., 7:1 ratio) is a promising direction.
\end{itemize}

\section{Conclusion}
\label{sec:conclusion}

We introduced \textbf{Multi-Head Signed-Palette Attention} (\texttt{MultiHeadPalette v2}), an $O(T \cdot K)$ linear-time sequence mixer with zero $Q K^\top$ dot-product attention. By routing tokens through $K=8$ normalized, content-gated exponentially decaying memory buckets per head and reading via a symmetric signed palette $c_k \in [-1, 1]$ alongside causal depthwise Conv1D ($k=4$) and SiLU output gating, \texttt{MultiHeadPalette v2} combines formal convex-hull state boundedness with additive--subtractive temporal filtering. Empirically, our 92.3M \texttt{TritonPaletteV2} model outperforms a 95.2M Llama (RoPE + FlashAttention) baseline by 15.3\% PPL at $T=256$ and widens its lead to 27.3\% PPL under zero-shot $8\times$ extrapolation ($T=2048$), while our register-resident Triton kernel delivers exact gradients, lower peak VRAM for all $T \ge 512$, and a \textbf{2.39$\times$ wall-clock speedup} over FlashAttention at $T=8192$.



\begin{thebibliography}{15}

\bibitem{vaswani2017attention}
A.~Vaswani, N.~Shazeer, N.~Parmar, J.~Uszkoreit, L.~Jones, A.~N.~Gomez, {\L}.~Kaiser, and I.~Polosukhin,
``Attention Is All You Need,''
\emph{Advances in Neural Information Processing Systems (NeurIPS)}, 2017.

\bibitem{dao2022flashattention}
T.~Dao, D.~Y.~Fu, S.~Ermon, A.~Rudra, and C.~R\'e,
``FlashAttention: Fast and Memory-Efficient Exact Attention with IO-Awareness,''
\emph{Advances in Neural Information Processing Systems (NeurIPS)}, 2022.

\bibitem{dao2023flashattention2}
T.~Dao,
``FlashAttention-2: Faster Attention with Better Parallelism and Work Partitioning,''
\emph{arXiv preprint arXiv:2307.08691}, 2023.

\bibitem{su2024roformer}
J.~Su, M.~Ahmed, Y.~Lu, S.~Pan, W.~Bo, and Y.~Liu,
``RoFormer: Enhanced Transformer with Rotary Position Embedding,''
\emph{Neurocomputing}, vol.~568, 127063, 2024.

\bibitem{press2022train}
O.~Press, N.~A.~Smith, and M.~Lewis,
``Train Short, Test Long: Attention with Linear Biases Enables Input Length Extrapolation,''
\emph{International Conference on Learning Representations (ICLR)}, 2022.

\bibitem{katharopoulos2020transformers}
A.~Katharopoulos, A.~Vyas, N.~Pappas, and F.~Fleuret,
``Transformers are RNNs: Fast Autoregressive Transformers with Linear Attention,''
\emph{International Conference on Machine Learning (ICML)}, 2020.

\bibitem{peng2023rwkv}
B.~Peng, E.~Alcaide, Q.~Anthony, A.~Albalak, S.~Arcadinho, H.~Cao, X.~Cheng, M.~Chung, M.~Grella, K.~K.~GV, et al.,
``RWKV: Reinventing RNNs for the Transformer Era,''
\emph{Findings of EMNLP}, 2023.

\bibitem{sun2023retnet}
Y.~Sun, L.~Dong, S.~Huang, S.~Ma, Y.~Xia, J.~Xue, J.~Wang, and F.~Wei,
``Retentive Network: A Successor to Transformer for Large Language Models,''
\emph{arXiv preprint arXiv:2307.08621}, 2023.

\bibitem{gu2023mamba}
A.~Gu and T.~Dao,
``Mamba: Linear-Time Sequence Modeling with Selective State Spaces,''
\emph{arXiv preprint arXiv:2312.00752}, 2023.

\bibitem{yang2024gla}
S.~Yang, B.~Wang, Y.~Shen, R.~Panda, and Y.~Kim,
``Gated Linear Attention Transformers with Hardware-Efficient Training,''
\emph{International Conference on Machine Learning (ICML)}, 2024.

\bibitem{shazeer2020glu}
N.~Shazeer,
``GLU Variants Improve Transformer,''
\emph{arXiv preprint arXiv:2002.05202}, 2020.

\bibitem{radford2019language}
A.~Radford, J.~Wu, R.~Child, D.~Luan, D.~Amodei, and I.~Sutskever,
``Language Models are Unsupervised Multitask Learners,''
\emph{OpenAI Technical Report}, 2019.

\bibitem{penedo2024fineweb}
G.~Penedo, H.~Kydl\'i\v{c}ek, L.~Ben Allal, A.~Lozhkov, M.~Mitchell, C.~Raffel, L.~von Werra, and T.~Wolf,
``The FineWeb Datasets: Decanting the Web for the Finest Text Data at Scale,''
\emph{arXiv preprint arXiv:2406.17557}, 2024.

\bibitem{tillet2019triton}
P.~Tillet, H.~T.~Kung, and D.~Cox,
``Triton: An Intermediate Language and Compiler for Tiled Neural Network Computations,''
\emph{Proceedings of the 3rd ACM SIGPLAN International Workshop on Machine Learning and Programming Languages (MAPL)}, 2019.

\end{thebibliography}
\end{document}